%% file: main.tex
\documentclass[a4paper,twoside]{article}

\usepackage{epsfig}
\usepackage{subcaption}
\usepackage{calc}
\usepackage{amssymb}
\usepackage{amstext}
\usepackage{amsmath}
\usepackage{amsthm}
\usepackage{multicol}
\usepackage{pslatex}
\usepackage[hidelinks]{hyperref}
\usepackage{natbib}
\usepackage{algorithm2e}
\usepackage{booktabs}
\usepackage[bottom]{footmisc}

\usepackage{array}
\usepackage[table]{xcolor}
\usepackage{flushend}

\newcolumntype{C}[1]{>{\centering\arraybackslash}p{#1}}

\usepackage{SCITEPRESS}

\begin{document}

\title{Selecting Meaningful Images: The Importance of Global and Local Visual Cues in EQA}

\author{\authorname{Bart J. Verhoef\sup{1,2}\orcidAuthor{0009-0002-7643-895X}, Gertjan Burghouts\sup{1}\orcidAuthor{0000-0001-6265-7276} and Ronald Poppe\sup{2}\orcidAuthor{0000-0002-0843-7878}}
\affiliation{\sup{1}TNO, The Hague, The Netherlands}
\affiliation{\sup{2}Utrecht University, Utrecht, The Netherlands}
\email{b.j.verhoef1@tue.nl, gertjan.burghouts@tno.nl, r.w.poppe@uu.nl}
}


\abstract{Embodied Question Answering (EQA) challenges agents to explore an environment and select relevant visual information to answer questions posed in natural language. Current EQA systems predominantly use Vision-Language Models (VLMs) to handle perception, language understanding, and action, making it difficult to assess their capabilities in each individual dimension. In this work, we present a novel preprocessing step that focuses specifically on the vision-language integration problem, independent of action or navigation. Our method leverages global scene embeddings and grounded object centric features to identify relevant frames. To improve object-level grounding, we use a large language model (LLM) to extract explicitly stated and contextually implied objects. Evaluated on the OpenEQA EM-EQA benchmark, using both global and local visual cues achieves an average LLM-Match score of $70.8\%$, improving the state of the art by $15.5$ percentage points. By reducing the number of frames processed, our approach increases correctness, reduces computational cost and improves explainability of decisions. Code and prompt template are available here: \href{https://github.com/vleerman/eqa-frame-selection}{https://github.com/vleerman/eqa-frame-selection}.}

\maketitle
\setcounter{footnote}{0}

\section{INTRODUCTION}
\label{sec:introduction}
\input{introduction}


\section{RELATED WORK}
\label{sec:related_work}
\input{relatedwork}

\section{INTEGRATION OF GLOBAL AND LOCAL VISUAL CUES FOR FRAME SELECTION}
\label{sec:methods}
\input{methods}


\section{EXPERIMENTS AND RESULTS}
\label{sec:experiments}
\input{experiments}


\section{DISCUSSION AND CONCLUSION}
\label{sec:discussion}
\input{discussion}


\label{sec:conclusion}
\input{conclusion}

\bibliographystyle{apalike}
\bibliography{references}

\end{document}

%% file: introduction.tex
Embodied question answering (EQA) requires a robot to navigate an unknown 3D environment and answer questions given in natural language within this environment~\citep{eqa_2018}. Example questions include \textit{'What color is the couch in the living room?', 'What can I eat?'} and \textit{'Are all cabinet drawers closed?'}. Solving EQA enables efficient autonomous exploration for different kinds of robots and intuitive language-based human-robot interaction. These robots could then be used reliably for inspections or scouting missions in dangerous or unknown environments, reducing the risk to people. The robot has to explore such environments based on visual cues, handle navigation, and answer once sufficiently confident. These answers can be a choice from a set of given options~\citep{ren2024explore,saxena2024grapheqa} or open-ended~\cite{OpenEQA2023}. 

Recent methods in EQA have increasingly relied on Vision-Language Models (VLMs)~\citep{ren2024explore,saxena2024grapheqa,long2024instructnav}. A trend is to provide these models with additional contextual inputs, such as semantic maps, scene graphs and previous visual observations, to improve navigation efficiency and question-answering accuracy. Although it is necessary to endow robots with spatial grounding and semantic understanding, methods that provide an information-rich context to a VLM still fall short of achieving human-level performance~\citep{saxena2024grapheqa,long2024instructnav}. This suggests that evidence selection, rather than context volume, is a key bottleneck. Moreover, with larger and more diverse inputs, identifying relevant information becomes harder, limiting interpretability and control. Finally, the effectiveness of these approaches is constrained by the capabilities of the underlying VLM; if a VLM itself struggles to reason about the environment, providing more context becomes inefficient in terms of both time and computational resources.

\begin{figure*}[t]
\centering
\begin{subfigure}[t]{0.48\textwidth}
\centering
\includegraphics[width=0.95\textwidth]{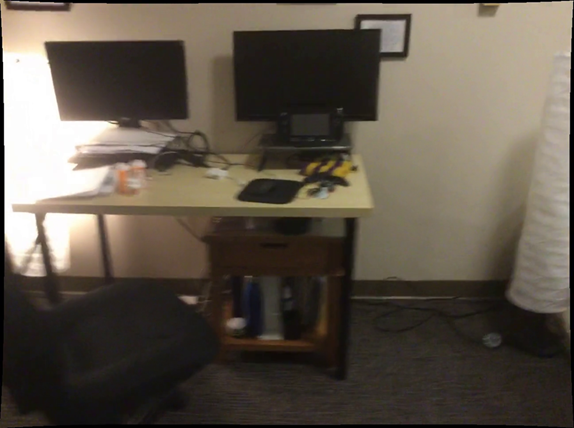} 
\caption{Incorrect frame selected by the scene centric Prism-DinoSigLib7b model~\citep{karamcheti2024prismatic}}
\label{fig:subim1a}
\end{subfigure}
\begin{subfigure}[t]{0.48\textwidth}
\centering
\includegraphics[width=0.95\textwidth]{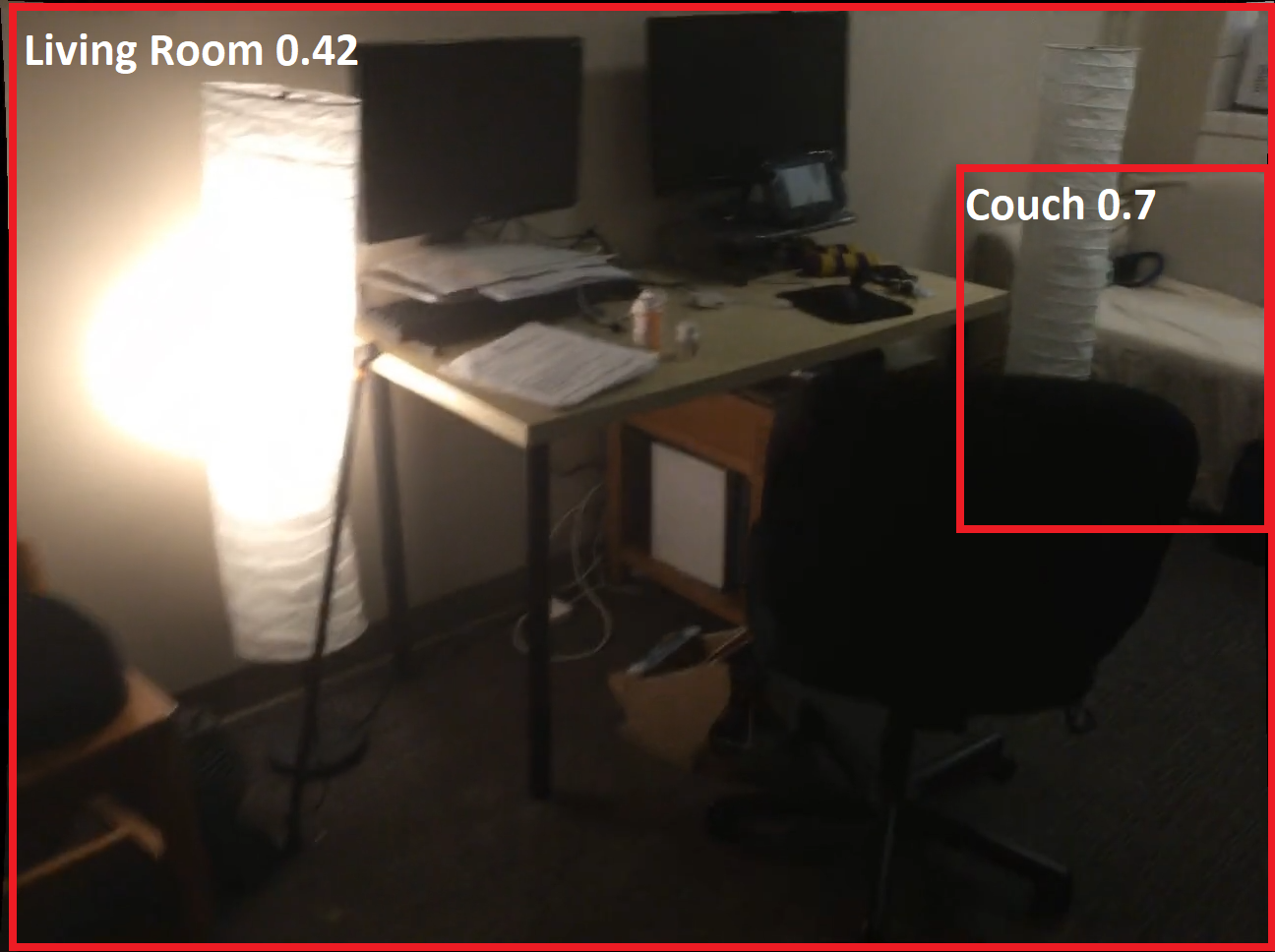}
\caption{Correct frame selected by our object centric based method after reasoning about relevant objects}
\label{fig:subim1b}
\end{subfigure}

\vspace{4pt}

\caption{Frames selected by two different approaches for the question \textit{What color is the couch in the living room?} Frame \ref{fig:subim1a} lacks a couch, highlighting the limitation of relying solely on global scene context. Our object-centric approach improves frame selection by ensuring the image contains the referenced objects, as shown in frame \ref{fig:subim1b}.}
\label{fig:introimage}
\end{figure*}

To better understand and evaluate vision-language integration, we focus on the Episodic Memory EQA (EM-EQA) task~\citep{OpenEQA2023}. EM-EQA removes exploration by using egocentric video trajectories, ensuring the answer is contained within the episode history. This allows for a fair evaluation on question answering performance.

The best performing baseline currently employs a multi-frame VLM~\citep{OpenEQA2023}, but simply increasing the number of frames does not necessarily increase the performance of VLMs~\citep{fu2024video}. Processing many frames also brings practical complications within real-time robotics. A robot's decision-making ability must be fast, and processing fewer frames is preferred from a computational point of view. Finally, in human-robot interaction, aggregating many frames obscures which observations the model relied on, limiting interpretability. 

Frame selection methods offer a promising alternative to address the aforementioned problems: they  simplify verification, and enable faster decision-making by narrowing the visual context to a single, relevant frame. However, existing methods often rely on global scene-level similarity between image and question embeddings~\citep{ren2024explore,saxena2024grapheqa}, which can miss key object-level cues needed for accurate reasoning. For example, in one OpenEQA episode~\citep{OpenEQA2023}, the PrismDinoSigLib7b model~\citep{karamcheti2024prismatic} employed by~\citeauthor{ren2024explore} selected a visually similar frame that failed to include a couch, an object critical to answering the question (Figure \ref{fig:subim1a}). Our proposed frame selection method incorporates an object centric based method, which enables it to select a frame where the couch is visible (Figure \ref{fig:subim1b}), correcting this failure mode. This suggests that scene-level similarity alone may be insufficient, especially when specific objects are required for answering.

In this paper, we focus on EM-EQA as a controlled setting for studying vision–language grounding over egocentric observations. By using pre-recorded trajectories, EM-EQA removes confounding factors such as navigation, exploration, and policy learning. Accordingly, we do not address embodied control or exploration strategies, nor do we propose new vision–language models. Instead, our goal is to isolate and evaluate a single subproblem: selecting minimal but sufficient visual information from an episode history that supports accurate question answering.

Our main contributions are as follows:
\begin{itemize}
    \item We introduce a hybrid frame selection method that combines scene- and object-level cues to improve frame selection for question answering in EM-EQA.
    \item Within this hybrid method, we introduce a novel two-stage object centric frame selection pipeline, which grounds frame selection in object references extracted from the question, enabling more accurate and transparent selection.
    \item We achieve state-of-the-art results on the OpenEQA EM-EQA ScanNet dataset, with a 15.5 percentage points improvement over the prior best multi-frame GPT4-V baseline~\citep{OpenEQA2023}.
\end{itemize}
The remainder of the paper describes related work, our method, evaluation, and analysis.

%% file: relatedwork.tex
\begin{figure*}[ht]
    \centering
    \includegraphics[width=1.0\textwidth]{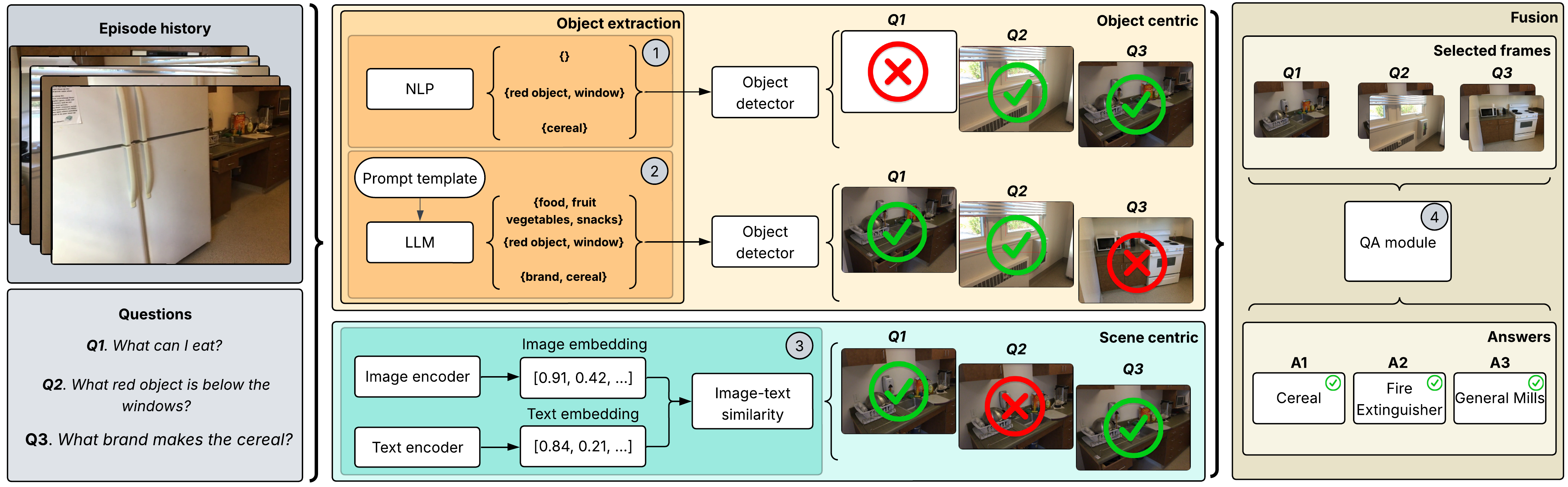}
    \caption{Architecture of our frame selection method for EQA, which fuses scene centric and object centric cues}
    \label{fig:architecture}
\end{figure*}

\textbf{Navigation with foundation models} began with object goal navigation~\citep{chaplot2020objectnav}, where the goal is to find an object in an unknown environment. After this, tasks emerged that tested broader capabilities of foundation models, such as vision language navigation~\citep{krantz2020beyond} and demand-driven navigation~\citep{wang2024find}. Vision language navigation assesses the execution of a list of commands given in natural language, while demand-driven navigation requires a robot to interpret an ambiguous question and give an answer based on the affordances of the environment. These tasks can be seen as the assessment of autonomous capabilities of agents in reaching a goal in an unknown environment. \citeauthor{ren2024explore} released the HM-EQA dataset to test the capabilities of these models in solving tasks autonomously in five different categories: identification, counting, existence, state, and location. These tasks have in common that they assess the end-to-end performance of a framework, which makes it difficult to understand where limitations arise and improvements can be made. 
\citeauthor{OpenEQA2023} proposed the OpenEQA EM-EQA dataset that tests vision-language integration in isolation, excluding action. This allows for a clearer evaluation and analysis of a framework’s vision-language capabilities. Their best performing baseline, the multi-frame GPT4-V model, achieved a $55.3\%$ LLM-match score, well below human-level performance ($86.8\%$). This performance gap highlights that VLMs still struggle with question answering, so expecting them to perform reliable actions without good perception is unrealistic. 

%% file: methods.tex
\textbf{Perceptual cues.} Answering questions in an unknown environment requires identifying and selecting visual information relevant to the query. Some questions need scene level information, such as spatial layout or environmental conditions, while others require recognizing specific objects, their properties, or their states. Relying solely on either comes with the risk of missing important information. 

We therefore distinguish two complementary types of perceptual cues: global visual cues and local visual cues. Global visual cues provide information about the image's overall composition such as the relative position of objects to each other, but also about the scenery such as weather and lighting conditions. Local visual cues provide information about the objects in a scene such as their identity, color and shape. Global visual cues can be extracted with foundation models that are trained on image-text embedding similarity, such as Prism-DinoSigLib~\citep{karamcheti2024prismatic}, CLIP~\citep{clip2021radford} and BLIP-2~\citep{li2023blip} and they have been successfully used in embodied navigation tasks~\citep{ren2024explore,gadre2023cows,yokoyama2024vlfm}. Local visual cues can be extracted with grounded foundation models which often use a multi-modal backbone such as CLIP. Models extracting these features have been further trained on bounding box and label information to detect objects in an image. Foundation models that can be used for this task are GLIP~\citep{li2022grounded}, GroundingDino~\citep{liu2023grounding} and OWLv2~\citep{minderer2023scaling}. \citeauthor{zhou2023esc} successfully integrated GLIP in object navigation to identify rooms and objects with bounding boxes, achieving a higher overall performance than CLIP-on-Wheels~\citep{gadre2023cows}, which only relied on global visual cues. A key challenge in extracting local visual cues is that these models rely on objects or rooms, and these are not always explicitly available in the textual task description and goal objects often have to be deduced based on the question. For example, a question might be \textit{'How can I watch a movie?'} without explicitly mentioning a laptop or monitor, yet recognizing that these devices are worth searching for is essential to answer correctly. 

To address these complementary requirements, we propose a vision-language framework to extract question-relevant perceptual information based on global and local visual cues (see Figure \ref{fig:architecture}). The framework comprises three frame selection modules that can be used independently or in combination: the object centric NLP (OC-NLP), object centric LLM (OC-LLM), and scene centric (SC) modules (see (1,2 and 3 respectively) in Figure \ref{fig:architecture}). The output is passed to a question-answering (QA) module (see (4) in Figure \ref{fig:architecture}) that produces the final output.

\textbf{Object centric with NLP}. To extract terms that refer to objects mentioned in a question, we apply NLP techniques, using spaCy~\citep{Honnibal_spaCy_Industrial-strength_Natural_2020} and NLTK~\citep{Bird_Natural_Language_Processing_2009}. Specifically, we use part-of-speech tagging and dependency parsing to identify nouns and adjectives. This process also extracts the following abstract concepts: \textit{space}, \textit{food}, \textit{brand} and \textit{color}. These are not useful for visual grounding, so we filter them out by keyword-based filtering. The remaining terms are passed to an object detector, which is a vision model that identifies and locates object instances in an image. After detections on all frames have been obtained, we rank them by number of unique detected objects, breaking ties using summed confidence.

\textbf{Object centric with LLM}. In this module, we substitute the rule-based NLP component by an LLM with a prompt template. Using few-shot in-context learning~\citep{wang2020generalizing}, we instruct the LLM to extract both explicitly mentioned objects and contextually appropriate suggestions. For example, appropriate suggestions for the question \textit{What can I eat?} would be possible food items, such as snack, vegetable, fruit or candy. 
The prompt is designed to enable three kinds of behavior. First, it extracts explicitly stated object terms to preserve the original NLP functionality. Second, it can also infer relevant object suggestions when none are directly mentioned. Finally, it supports combining both explicit extraction and inferred suggestions, which is especially important for questions involving counterfactual reasoning. For example, in the question \textit{'Are all cabinet drawers closed?'} the model should return both 'cabinet drawer' and the implied counterfactual 'open drawer', as identifying a single 'open drawer' would be sufficient to answer the question negatively.
 
\textbf{Scene centric}. This module performs frame selection by computing the semantic relevance between each frame and the question. Unlike the object centric modules, it requires no question preprocessing or explicit object extraction, as it operates directly on the full image and question. By leveraging global, scene-level cues such as spatial layout and environmental context, it is particularly effective for questions involving attributes like lighting, time of day, or overall scene composition. This makes it a useful complement to the object centric modules, which focus on locating specific objects within a scene.

\textbf{QA module}. The QA module takes the ranked frames from each frame selection module, along with the question, and generates the final answer. The number of frames can vary between 1 and 3, depending on overlap and the number of modules used. The QA module itself is agnostic to the underlying architecture and can be implemented using a variety of question answering approaches, including pre-trained multimodal models, such as GPT4-o~\citep{hurst2024gpt}, or logic-based architectures, such as Aqua~\citep{basu2020aqua}.

%% file: experiments.tex
In this section we present our experiments and results. This section first presents the experimental setup, followed by an analysis of the individual performance of each module. Finally, we investigate the results obtained using the combined frames.

\subsection{Experimental Setup}
\textbf{Dataset and task formulation.} We evaluate our architecture on OpenEQA's EM-EQA dataset~\citep{OpenEQA2023}. This dataset consists of 1636 questions distributed over seven different categories: object recognition, object localization, attribute recognition, spatial understanding, object state recognition, functional reasoning, and world knowledge. Each category evaluates a distinct functional capability, ranging from relatively easy visual perception tasks, such as identifying objects, to more demanding tasks that require reasoning or external knowledge, such as understanding object affordances. 
The dataset contains 187 episode histories from HM3D~\citep{ramakrishnan2021habitat} and ScanNet~\citep{dai2017scannet}. The task of EM-EQA is defined as \textit{"generating an answer $A$ given a question $Q$ and episode history $H$ that is similar to the ground truth answer $A^*$"}~\citep{OpenEQA2023}. $H$ can be defined as a sequence of images $I$ sampled uniformly each timestep $t$. $n$ is the number of frames sampled. The frame selection task can be formulated as:
\begin{equation}
    argmax_{I\in\{I_1,I_2, \ldots, I_n\}}p(I | Q)
\end{equation} 
Or, in other words, find $I$ that is most relevant to answer $Q$.
In this work we restrict our evaluation to the ScanNet dataset, as~\citeauthor{OpenEQA2023} showed that performance is worse on HM3D due to the quality of the images, which occasionally have artifacts. The ScanNet subset contains 1079 questions from 100 different scenes.

Once a subset $\hat{I} \subseteq \{I_1,I_2, ..., I_n\}$ of relevant images is selected, the final step is to predict an answer. The subset can range from a single image to the full set depending on the chosen method. Answer prediction is formalized as $A = f(Q,\hat{I})$, where $f$ represents the question-answering module (described in Figure \ref{fig:architecture}). The answer is then evaluated on a five-point scale using the LLM-Match criteria described in the OpenEQA paper~\citep{OpenEQA2023}. The LLM-Match correctness score is calculated as follows:

\begin{equation}
    C = \frac{1}{N}\sum_{i}^{N}\frac{\sigma_{i}-1}{4}\times 100\%
\end{equation}

Here, $\sigma_i$ is the score for an individual answer, and $N$ is the number of questions. The subtraction of 1 and division by 4 normalize the five-point score to a 0–1 scale, where 1 maps to 0\% and 5 maps to 100\% correctness.

\textbf{Implementation details.} We uniformly sample 30 frames from every ScanNet~\citep{dai2017scannet} video (approximately 600 frames covering 30 seconds of recorded video), corresponding to one frame for every second on average. 
We use the open-source Llama-3.1-8B-Instruct model~\citep{grattafiori2024llama} as an LLM for object extraction, selected primarily for its accessibility and suitability for reproducible research.
Object detection is performed using OWLv2~\citep{minderer2023scaling}, specifically the owlv2-base-patch16-ensemble variant. As an open-vocabulary detector, OWLv2 can identify objects not seen during training.
Prism-DinoSigLib7b~\citep{karamcheti2024prismatic} is used as the scene centric module, selected for its strong performance in prior EQA work~\citep{ren2024explore}.
To generate answers, we use the multimodal GPT4-o model~\citep{hurst2024gpt}, which is capable of processing both single-frame and multi-frame inputs along with the question. This allows us to measure the performance impact of different frame selection methods while keeping the answer generation model fixed.
For evaluation, we compute LLM-Match scores using GPT4~\citep{achiam2023gpt}, as this model has a verified high agreement with human judgement~\citep{OpenEQA2023}.
All AI models have been used out-of-the-box, no training on any data has been done except for in-context learning for the LLM, which uses nine sample questions from the OpenEQA dataset.

\textbf{Baselines.} We use the current state-of-the-art multi-frame GPT4-V model that uniformly samples 50 frames from each video as our primary baseline and human performance as our secondary baseline~\citep{OpenEQA2023}. The multi-frame model enables us to assess whether selecting at most three informative frames, based on global (scene-level) and local (object-level) visual cues, can match or surpass performance achieved with the full video. Human performance serves as an upper bound to evaluate the reliability of our method.

\textbf{Ablations.} To assess the contribution of each individual component of our architecture, we evaluate all modules independently and in combination. We further analyze the two object centric modules to assess the impact of using a small LLM over hand-crafted rules. Finally, we compare the scene centric module with the stronger of the two object centric variants to evaluate the relative importance of global scene level context versus local object centric information for frame selection.

\newcolumntype{L}[1]{>{\raggedright\arraybackslash}p{#1}}

\begin{table*}[!ht]
\centering
\footnotesize 
\setlength{\tabcolsep}{1mm}
\caption{Average and per category correctness score (\%) on EM-EQA, showing the performance of baselines, module ablations and full architecture}
\begin{tabular}{@{}L{2.2cm}*{8}{C{1.45cm}}@{}}
 \toprule
 &\multicolumn{7}{c}{EQA Category}& \\
\cmidrule{2-8} \\ 
Method & object recognition & object localization & attribute recognition & spatial 
 understanding & object state recognition & functional reasoning & world knowledge & \cellcolor{lightgray}Average\\
 \midrule
 \textbf{Baselines} \\
 GPT4-V (50f)~\footnotemark[1]   & 51.4 & 53.3 & 65.2 & 42.6 & 57.7 & 63.8 & 52.3 & \cellcolor{lightgray}55.3 \\ 
 Human~\footnotemark[1]          & 87.9 & 77.3 & 87.9 & 86.7 & 98.7 & 81.8 & 87.2 & \cellcolor{lightgray} 86.8 \\ 
\midrule
 \textbf{Individual modules} \\
 OC-NLP         & 49.4 & 60.9 & 74.7 & 51.0 & 69.6 & 51.4 & 55.7 & \cellcolor{lightgray}59.3\\
 OC-LLM         & 51.8 & 60.6 & \textbf{76.2} & \textbf{51.7} & \textbf{73.9} & \textbf{65.4} & \textbf{61.9} & \cellcolor{lightgray} \textbf{63.3}\\
 Scene centric (SC)~\footnotemark[2] & \textbf{65.9} & \textbf{62.0} & 73.5 & 40.1 & 63.1 & 59.3 & 58.9 & \cellcolor{lightgray}60.6\\
 \midrule
 \textbf{Fusion} \\
 OC-NLP w/ OC-LLM   & 54.6 & 63.3 & 75.9 & 50.7 & 72.5 & 61.5 & 60.5 & \cellcolor{lightgray}63.0\\
 SC w/ OC-NLP   & 72.9 & 69.2 & 78.1 & 53.5 & 75.6 & 65.9 & 65.8 & \cellcolor{lightgray}69.0\\
 SC w/ OC-LLM   & 72.1 & 68.1 & 80.2 & 51.7 & \textbf{80.2} & 66.8 & 66.5 & \cellcolor{lightgray}69.6\\ 
 Full   & \textbf{73.2} & \textbf{69.5} & \textbf{81.0} & \textbf{54.3} & 77.6 & \textbf{69.7} & \textbf{69.0} & \cellcolor{lightgray}\textbf{70.8}\\
 \bottomrule
\end{tabular}
\label{table:allresults}
\end{table*}

\subsection{Quantitative Results}

\textbf{Main comparison.} In Table \ref{table:allresults} we observe that our proposed architecture (Full in Table \ref{table:allresults}) outperforms the multi-frame GPT4-V method across all categories. Our method achieves an average score of $70.8\%$, an overall improvement of $15.5$ percentage point over the primary baseline ($55.3\%$). Performance gains are most prominent on the object recognition ($21.8\%$) and object state recognition tasks ($19.9\%$). While our method still lags behind human performance ($86.8\%$), it significantly narrows the gap in average scores from 31.5 percentage points (multi-frame vs. human) to 16.0 percentage points.  

\textbf{Fusion.} To further investigate the value of integrating global and local visual cues, we examine the performance of combining the outputs of different modules (see \textit{Fusion} in Table \ref{table:allresults}). Specifically, we assess the effect of fusing the two object centric modules, as well as combinations of object centric and scene centric modules. We find that combining the two object centric modules leads to a slight decrease in overall performance ($63.0\%$) compared to using the LLM-based object centric module alone ($63.3\%$). In contrast, fusing either object centric module with the scene centric module yields a notable improvement in accuracy ($69.0\%$ and $69.6\%$). This pattern suggests that the scene centric and object centric modules capture partially complementary information, whereas the two object centric modules largely overlap in the information they use. To further explore these complementary strengths, we next analyze the performance of each individual module in more detail.

\begin{figure*}[t]
\centering
\begin{minipage}[t]{0.48\textwidth}
\centering
\includegraphics[width=0.95\textwidth]{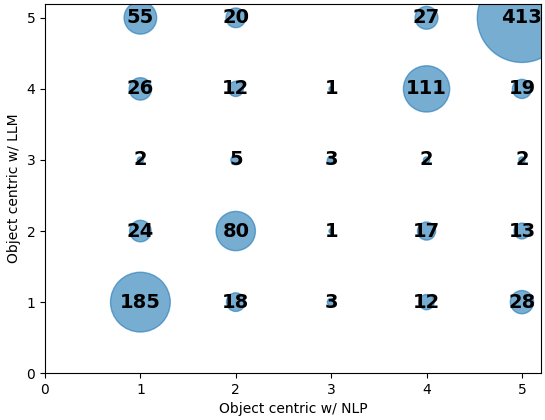} 
\caption{Agreement between NLP-based object centric and LLM-based object centric frame selection}
\label{fig:subim2a}
\end{minipage}
\hfill
\begin{minipage}[t]{0.48\textwidth}
\centering
\includegraphics[width=0.95\textwidth]{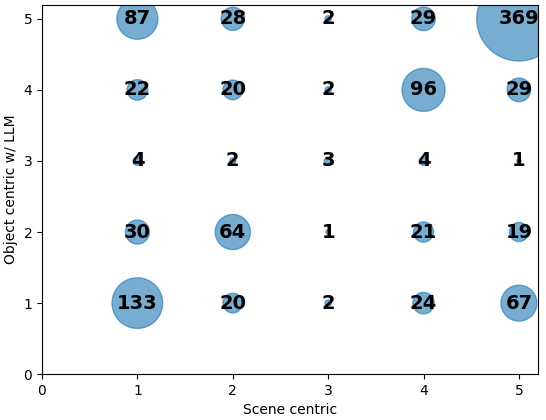}
\caption{Agreement between scene centric and LLM-based object centric frame selection}
\label{fig:subim2b}
\end{minipage}
\end{figure*}

\begin{figure*}[p] 
    \centering
    \includegraphics[width=\textwidth]{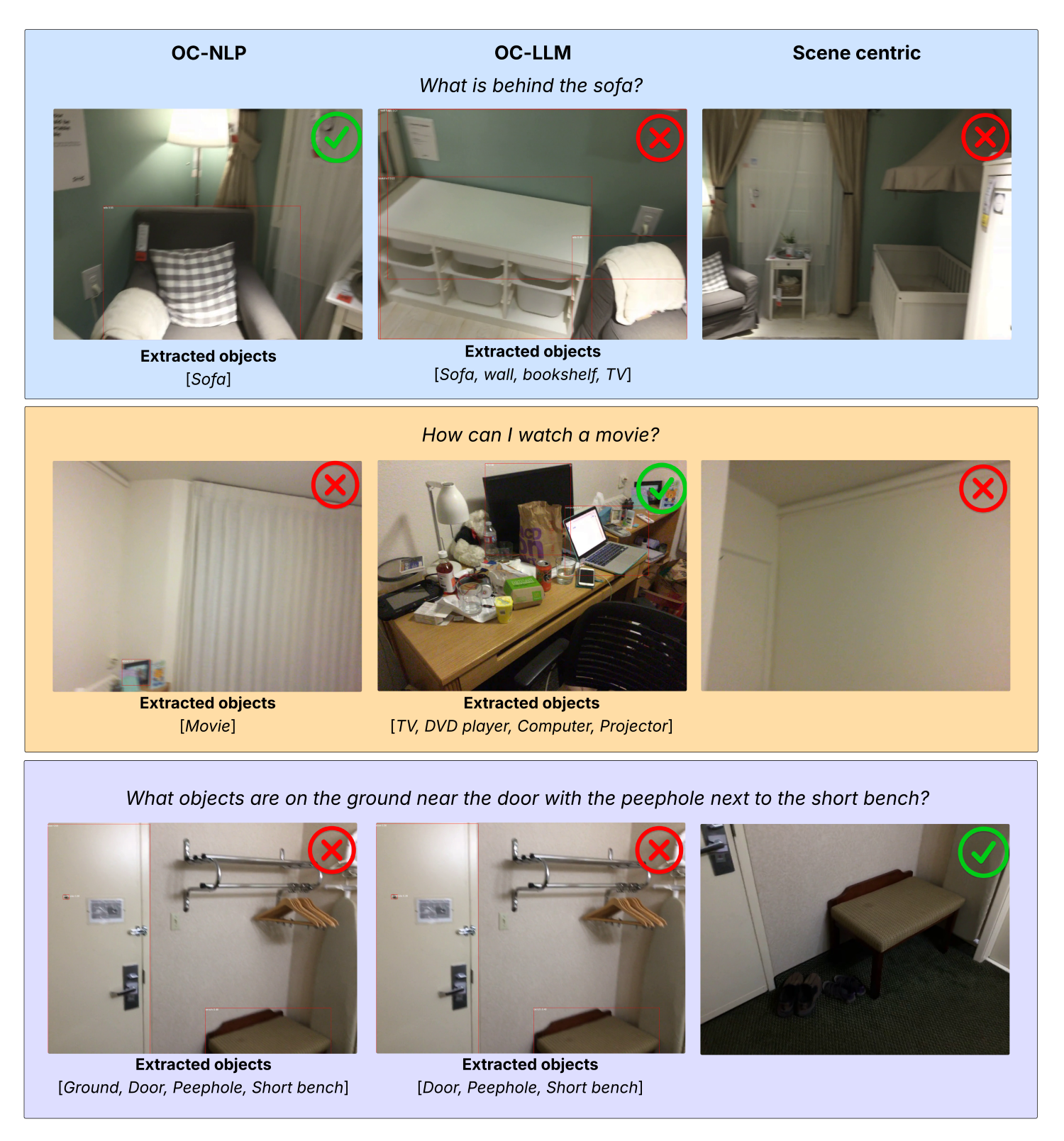}
   \caption{Qualitative results from each frame selection module. Each column shows the frame chosen by the object centric (NLP and LLM) and scene centric~\protect\citep{ren2024explore} modules. Top: The NLP module succeeds finding the main object, while the LLM adds distracting suggestions. Middle: The LLM provides useful contextual cues, improving selection over the NLP and scene centric modules. Bottom: The scene centric module captures the spatial context, selecting a better frame than the object centric modules. Our method integrates all three selected frames to arrive at the correct answer in every shown case.}
    \label{fig:qualitative}
\end{figure*}

\textbf{Individual modules.} The total and per-category scores for each individual module are reported under \textit{Individual modules} in Table \ref{table:allresults}. OC-NLP achieves an average score of $59.3\%$. Replacing its rule-based logic with an LLM increases performance to $63.3\%$, with improvements in six out of seven categories. The scene centric module achieves an average score of $60.6\%$, outperforming OC-LLM in object recognition and slightly on object localization.

Although OC-LLM outperforms OC-NLP in all categories, this improvement does not imply that it dominates the rule-based system in every instance. To examine their differences more closely, we analyze the agreement table between the two modules in Figure \ref{fig:subim2a}. The upward diagonal shows agreement between the two modules, while the downward diagonal shows disagreement between the two modules. More specifically, the cluster in the top-left corner shows examples where OC-LLM outperforms OC-NLP and the bottom-right corner vice versa. This figure shows that OC-LLM performs better overall, although there are cases in which OC-NLP outperforms OC-LLM.

To evaluate the relative importance of global and local visual cues, we also construct an agreement table between SC and OC-LLM (Figure \ref{fig:subim2b}). Here, the prominent clusters in both the top-left and bottom-right corners suggest that each method has unique strengths and often selects different frames. This observation is supported by Cohen’s kappa statistic~\citep{cohen1960coefficient}: we observe substantial agreement between OC-NLP and OC-LLM ($\kappa = 0.61$)~\citep{landis1977measurement} and only moderate agreement between OC-LLM and SC ($\kappa = 0.44$). The lower agreement between OC-LLM and SC, despite their comparable performance, highlights the complementary strengths of the two approaches and supports the hypothesis that combining both scene and object centric cues can enhance overall model performance.

\subsection{Qualitative Results}
Figure \ref{fig:qualitative} presents qualitative results for each individual module, with each column corresponding to frames selected by a specific module and demonstrating its contribution to frame selection.

\footnotetext[1]{Baseline from \citeauthor{OpenEQA2023}}
\footnotetext[2]{Baseline from \citeauthor{ren2024explore}}

In the first row, the NLP module accurately identifies the most relevant object, in this case a sofa, and selects the correct frame. In contrast, the LLM suggests additional objects, which in this case create noise and distract from the main object, causing it to select an incorrect frame. The scene centric module selects a frame with the key object only partially visible.

The second row illustrates the value of obtaining relevant object suggestions. The LLM suggests looking for contextually appropriate objects like a TV, DVD player, Computer, and Projector. In contrast, the NLP module, which extracts only the term \textit{Movie}, leads to an incorrect frame selection. The scene centric module also fails to identify a relevant frame and, due to the nature of this module, it is challenging to determine why this error occurred.

The last row demonstrates the merit of using a scene centric module. It selects a frame that includes all the necessary items such as the door, bench, and objects on the ground, allowing the question to be answered correctly. In contrast, both object centric modules focus on retrieving all mentioned objects and successfully locate them, but they select frames that lack the necessary spatial context (in this case the ground).

Overall, the results indicate that each module offers complementary strengths depending on the question context, showing the benefit of combining their approaches for robust frame selection.

%% file: discussion.tex
Our results demonstrate that a significant increase in performance can be achieved by actively selecting frames containing contextually relevant information for answering a question. Compared to previous work in EQA, this not only improves accuracy, but also reduces computational load and increases explainability of decisions. These benefits make our method well-suited as a lightweight preprocessing step, reducing the downstream VLM load, which is particularly important for faster decision-making in robotics.

The performance gain can be attributed to the complementary roles of global and local visual cues. Global visual cues are particularly useful for frame selection in questions where scenery or locating an unknown object relative to a known one are important. Local visual cues perform better in scenarios that involve identifying multiple known objects or finding a property of a known object. LLMs can support VLMs by suggesting relevant objects, compensating for the limitations of rule-based methods. The combination of these methods enables information-rich frame selection that aligns with both the question context and the presence of relevant visual objects.

Despite these improvements, frame selection in our method has certain limitations. First, it assumes that a single frame contains all information needed to answer a question, while information can be distributed across multiple frames. Second, we only process visual and textual information, without viewpoint orientation. Due to this, our method struggles with certain questions in the object recognition and spatial understanding category. A single frame here can contain sufficient visual information, but only if it is selected in relation to another frame. For example, answering a question that refers to an object 'across from' another may require identifying a frame containing the reference object, and then selecting a second frame corresponding to a rotated viewpoint.

%% file: conclusion.tex
In this paper, we presented a modular framework for frame selection in Embodied Question Answering that integrates both global and local visual cues. By combining scene centric and object centric modules, our approach improves the relevance of selected frames and enables more accurate question answering. The framework achieves an accuracy of $70.8\%$ on the OpenEQA EM-EQA ScanNet dataset, a $15.5$ percentage points improvement over the previous state of the art. These findings suggest that frame selection offers a lightweight and effective strategy for EQA, which is particularly useful in resource-constrained settings. Future work may explore spatial reasoning across multiple frames and the integration of viewpoint-aware frame selection.